\RequirePackage{fix-cm}
\documentclass[aos,preprint]{imsart}
\RequirePackage{amsthm,amsmath,amsfonts,amssymb}
\RequirePackage[numbers,sort&compress]{natbib}
\RequirePackage[hidelinks]{hyperref}
\startlocaldefs
\makeatletter
\def\journal@name{Preprint}
\makeatother
\DeclareRobustCommand{\authorstar}{\textsuperscript{*}}
\theoremstyle{plain}
\newtheorem{theorem}{Theorem}
\newtheorem{corollary}{Corollary}[theorem]
\newcommand{\R}{\mathbb R}
\newcommand{\Prb}{\mathbb P}
\newcommand{\E}{\mathbb E}
\newcommand{\M}{\mathcal M}
\newcommand{\Law}{\mathcal L}
\newcommand{\given}{\mid}
\DeclareMathOperator{\dist}{dist}
\DeclareMathOperator{\rank}{rank}
\endlocaldefs

\begin{document}
\begin{frontmatter}
\title{Analytical redundancy and the fundamental limits of fault detection: An information-theoretic perspective}
\runtitle{Analytical redundancy and fault information}
\begin{aug}
\author[A]{\fnms{Xin}~\snm{Li}}
\author[A]{\fnms{Rami}~\snm{Puzis}\authorstar}
\runauthor{X. Li and R. Puzis}
\address[A]{Faculty of Computer and Information Science, Ben-Gurion University of the Negev,
Be'er Sheva, South District, Israel}
\end{aug}

\begin{abstract}
A physical constraint can hold under both normal and faulty operation.
How much diagnostic information can a detector recover from such constraints?
We require a residual to have the same distribution at every legitimate state
and to preserve an exact feasibility check. We split label entropy into
four contributions. They measure what feasibility reveals, what the residual
adds, what the remaining measurements add and what remains uncertain.
For a classifier that uses the residual, we separate three sources of excess
logarithmic loss. They arise from the restriction on residuals, the chosen
residual and the predicted probabilities. We also show why counting independent
constraints cannot determine their diagnostic value.
\end{abstract}

\end{frontmatter}

\section{Introduction}

A fault can change how often a system visits each state while preserving
every physical equation. In that case, every exact consistency check passes.
The measurements may still distinguish the fault from normal operation.

Physical laws, logical relations and computational rules restrict which
observations can occur together. Deriving these restrictions and checking
them can require substantial effort. Their diagnostic value depends on how
a fault changes the distribution of the observations. A physics-informed
detector can use a constraint without measuring its contribution.
A data-driven detector can predict a fault accurately while leaving the
source of its evidence unclear.

We study three questions. Let \(Y\) be the recorded measurements and \(L\)
a binary label. We use \(L=1\) for a legitimate measurement and \(L=0\)
for a faulty one. A residual \(R=r(Y)\) measures a discrepancy with the
model. We call it admissible when it preserves the exact feasibility check
and has the same distribution at every legitimate state.

\emph{Availability.} How much can the measurements tell us about the label?
The reduction in uncertainty is \(I(L;Y)\) bits. Even a detector with
access to all measurements faces the remaining uncertainty \(H(L\given Y)\).

\emph{Preservation.} How much can an admissible residual retain?
We maximize \(I(L;R)\) over such residuals. The restriction makes the
false alarm probability of any fixed residual test the same at each
legitimate state. It can also remove evidence of a fault.

\emph{Utilization.} How well does a classifier use the retained evidence?
For a fixed residual, we compare its predicted probabilities with the
true conditional probabilities given that residual. We measure the
difference by excess expected logarithmic loss.

Our central result is the four-part decomposition in
Theorem~\ref{th:split}. It separates the information in an exact check,
the additional evidence in a residual, the evidence left in the other
measurements and the uncertainty left after all measurements are known.
The chain rule gives the identity. The physical restrictions on the
residual determine how much information the first two terms can carry.
Theorem~\ref{th:loss} then separates the loss imposed by those restrictions
from the losses due to residual design and probability prediction.

\newpage
\section{Related work}

\subsection{Analytical redundancy and quantitative diagnosability}
An instantaneous constraint links simultaneous readings. A temporal
constraint links readings and known inputs across time. Both allow a
consistency check without observing the full state. Chow and
Willsky~\cite{chow} developed this approach for linear systems.
Staroswiecki and Comtet-Varga~\cite{star} derived redundancy relations
for nonlinear systems governed by polynomial equations.
We use R\'enyi information dimension~\cite{wu} to count locally
independent constraints on clean measurements.

Eriksson, Frisk and Krysander~\cite{diagnosis} quantified how well
stochastic linear models distinguish fault modes. They used
Kullback--Leibler divergence to assess detectability and isolation
before designing a diagnosis algorithm. We fix a label prior and ask
how much of the information in the measurements survives the restriction
to admissible residuals.

\subsection{Ancillarity and invariant representation learning}
A statistic is ancillary for a parameter if its distribution is the
same at every value of that parameter~\cite{ancillary}. In our family
of legitimate measurement laws, the state plays the role of this
parameter. We impose no such restriction on faulty measurements.

Louppe, Kagan and Cranmer~\cite{pivot} trained predictors to retain
accuracy while removing dependence on a nuisance parameter. They also
considered independence within a class. Zhao et al.~\cite{invariant}
studied limits on the predictive information that invariant representations
can retain. We require the same residual law at every legitimate state.
We also require the residual to report any exact violation of feasibility.
These conditions let us distinguish two sources of residual information
in Theorem~\ref{th:split}.

\subsection{Information loss and prediction}
Geiger and Kubin~\cite{geiger} studied information loss under deterministic
maps. L\"u and Yu~\cite{lu} used conditional mutual information to assess
additional features in fault diagnosis. We order the evidence by the
physical role of each observation. We then use the logarithmic score
studied by Gneiting and Raftery~\cite{score} to express prediction loss in
the same units as information loss.

\section{Analytical redundancy}

An independent constraint gives a distinct direction in which a clean
measurement can violate the model. We first count these directions.
This calculation needs neither a fault distribution nor a classifier.

Fix the known inputs and observation times. Let \(\M\subset\R^m\)
contain exactly the clean measurements allowed by the nominal equations.
The unknown states and disturbances may vary. For a temporal check,
stack all readings in time order. Then \(m\) counts all entries in the window.

At \(y\in\M\), a local equality is a continuously differentiable scalar
function that vanishes on \(\M\) near \(y\). Equalities are independent
at \(y\) if their gradients there are linearly independent. Let \(n_R(y)\)
be the largest number of such equalities. The count is local.
It excludes inequalities.

All logarithms are to base two. For a random vector \(V\), set
\(Q_k(V)=\lfloor kV\rfloor\) coordinate by coordinate.
Its information dimension is
\[
 d(V)=\lim_{k\to\infty}\frac{H(Q_k(V))}{\log_2 k}
\]
when this limit exists. Each entropy in the ratio is discrete.
The grid has side length \(1/k\). Doubling \(k\) adds one bit of
precision per coordinate. The dimension measures how fast the joint
entropy grows as we refine the grid.

\begin{theorem}[Number of independent constraints]\label{th:dimension}
Let \(\M\) be a \(C^1\) embedded submanifold of \(\R^m\) of dimension
\(s\), without boundary. Suppose the clean legitimate measurement
\(Y^{\mathrm{clean}}\) has compact support in \(\M\).
Assume its density with respect to \(s\)-dimensional volume on \(\M\)
is bounded. Then
\[
 H(Q_k(Y^{\mathrm{clean}}))=s\log_2 k+O(1).
\]
At every \(y\in\M\),
\begin{equation}\label{eq:count}
 n_R(y)=m-s=m-d(Y^{\mathrm{clean}}).
\end{equation}
\end{theorem}

\begin{proof}
Each equality has zero derivative along every curve in \(\M\) through
\(y\). Its gradient is perpendicular to the tangent space. This leaves
at most \(m-s\) independent gradients. After permuting coordinates, write
\(\M\) locally as \(v=g(u)\), with \(u\in\R^s\). The derivative of
\(v-g(u)\) with respect to \(v\) is the identity. Its entries give
\(m-s\) independent equalities.

Cover the compact support by finitely many such graphs. Choose bounded
coordinate balls on which the derivatives are bounded. On each graph,
a base cube of side \(1/k\) maps to a set of diameter at most \(a/k\)
for a fixed \(a\). This set meets a bounded number of measurement cubes.
At most \(b k^s\) cubes therefore meet the support. The entropy is at
most \(s\log_2 k+\log_2 b\).

Each measurement cube projects onto a base cube of side \(1/k\).
The derivative bound limits the graph volume in that cube to a constant
times \(k^{-s}\). Sum over the finite cover and use the density bound.
Each cell has probability at most \(c k^{-s}\). The entropy is at least
\(s\log_2 k-\log_2 c\). The two bounds give \eqref{eq:count}.
\end{proof}

\begin{corollary}[Linear measurements]\label{cor:linear}
Let \(\M=b+\operatorname{im}A\) and \(Y^{\mathrm{clean}}=AX+b\).
Suppose \(A\) has \(m\) rows and \(X\) has a bounded, compactly supported
Lebesgue density. Then \(n_R=m-\rank A\) throughout \(\M\).
\end{corollary}
\begin{proof}
Project \(X\) onto the orthogonal complement of the kernel of \(A\).
Integrating the bounded density along the bounded part of each fiber
gives a bounded density there. The restriction of \(A\) to this space
is invertible onto its image. Apply Theorem~\ref{th:dimension}.
\end{proof}

The model fixes \(\M\). A sampling law concentrated on a smaller set
may give a lower dimension. An independent nondegenerate Gaussian
measurement error gives a full-dimensional density. Either effect can
obscure the number of physical constraints.

\section{Admissible and optimal residuals}

Theorem~\ref{th:dimension} counts constraints with independent gradients.
The gradients describe the clean measurement set. Noise raises a separate
question. Can we construct a residual whose distribution is unchanged
when the legitimate state changes?

Let \(Y\in\R^m\) be the observed measurement, including any noise.
Let \(L=1\) mean legitimate and \(L=0\) mean faulty.
Write \(\pi=\Prb(L=0)\), where \(0<\pi<1\).
The unknown state \(X\) ranges over \(\mathcal X\) during legitimate
operation. It may represent an entire state history.

For each \(x\in\mathcal X\), the measurement model supplies a probability law
\[
 P_x(B)=\Prb(Y\in B\given X=x,L=1).
\]
The model specifies a law for every admissible state, including states
that occur with probability zero. We assume \(P_x(B)\) is measurable
in \(x\) for each measurable \(B\).
The legitimate law of \(Y\) is their mixture over the legitimate states.
Write \(P_{\mathrm f}\) for the law of \(Y\) given \(L=0\).

\subsection{Feasibility and state independence}
Let \(F\subseteq\R^m\) be the measurable set of feasible readings under
the observation model. We require \(P_x(F)=1\) for every \(x\). Define
\begin{equation}\label{eq:feas}
 C=\mathbf 1_{\{Y\in F\}}.
\end{equation}
Thus \(C=0\) certifies a fault. A faulty measurement may still have
\(C=1\). The set \(F\) includes the effects of admissible noise.
It can differ from the clean set \(\M\). With full Gaussian noise
one can take \(F=\R^m\). A threshold with a positive false alarm rate
cannot serve as this exact check.

A residual \(R=r(Y)\) is \emph{admissible} if it meets two conditions.
First, there is a single probability law \(Q_r\) such that
\begin{equation}\label{eq:state}
 P_x\{r(Y)\in B\}=Q_r(B)
 \quad\text{for every }x\in\mathcal X\text{ and measurable }B.
\end{equation}
Second, a measurable function \(c\) recovers the feasibility check,
\begin{equation}\label{eq:recoverc}
 c(r(y))=\mathbf 1_{\{y\in F\}}\qquad (y\in\R^m).
\end{equation}
Let \(\mathcal R\) be the class of these maps \(r\).
All maps are measurable. Their outputs lie in standard Borel spaces,
which include finite sets and Euclidean spaces.

Condition~\eqref{eq:state} applies only to legitimate measurements.
It implies the same residual law under every mixture of legitimate
states. The check \(C\) alone is admissible. Any map satisfying
\eqref{eq:state} can retain \(C\) by appending it to its output.
This preserves \eqref{eq:state} because \(C=1\) under every \(P_x\).
Appending \(C\) cannot decrease information about \(L\).

\begin{theorem}[Existence of a varying residual]\label{th:state}
An admissible residual can vary under legitimate operation if and only
if some measurable \(E\subseteq F\) and some \(0<p<1\) satisfy
\begin{equation}\label{eq:event}
 P_x(E)=p\qquad\text{for every }x\in\mathcal X.
\end{equation}
In the additive model \(Y=AX+b+V\), suppose \(\mathcal X=\R^n\)
and the noise \(V\) has the same law at every legitimate state.
A linear statistic \(W(Y-b)\) satisfies \eqref{eq:state} exactly when
\(WA=0\). The largest possible row rank of \(W\) is \(m-\rank A\).
\end{theorem}

\begin{proof}
Suppose the legitimate output varies. Then some set \(B\) has
\(0<Q_r(B)<1\). Indeed, take a countable family of measurable sets
that separates points. If all have probability zero or one, replace
each zero-probability set by its complement. The intersection now has
probability one and contains at most one point. This contradicts
variation. Take \(E=F\cap r^{-1}(B)\) and use \(P_x(F)=1\).
Conversely, \((C,\mathbf 1_{\{Y\in E\}})\) has the required law.

For the linear claim, the output at state \(x\) has the law of
\(WV+WAx\). A probability law on Euclidean space cannot equal its
translate by a nonzero vector. Indeed, projection onto that vector
would give equal mass to all consecutive half-open intervals of one
period. Their masses cannot sum to one. Comparing \(x\) with zero gives
\(WAx=0\) for all \(x\). The converse follows by substitution. The rows
of \(W\) can span exactly the left null space of \(A\).
\end{proof}

The rank count concerns independent equations. Whether their outputs
fluctuate depends on the noise. With noiseless readings a residual can
be constant at every legitimate state and still detect violations.
For nonlinear equations, vanishing on \(\M\) alone does not imply
\eqref{eq:state} after noise is added.

\subsection{Diagnostic relevance}
A residual can satisfy the state condition and still have the same law
under both labels. To test its diagnostic value, we compare these laws.

For any observation \(V\), write \(p_V=\Prb(L=1\given V)\). Define
\[
 h_2(p)=-p\log_2 p-(1-p)\log_2(1-p),\qquad
 H(L\given V)=\E h_2(p_V),
\]
with \(0\log_2 0=0\). Then \(H(L)=h_2(\pi)\) and
\(I(L;V)=H(L)-H(L\given V)\). The information added by \(U\) after
observing \(V\) is \(I(L;U\given V)=H(L\given V)-H(L\given U,V)\).
These quantities are finite for every observation law.

\subsection{Optimal residual information}
Fix the prior, the legitimate state distribution and the fault law.
Define
\begin{equation}\label{eq:optimal}
 I_{\mathrm{res}}^*=\sup_{r\in\mathcal R} I(L;r(Y)),\qquad
 I_{\mathrm{comp}}^*=I(L;Y)-I_{\mathrm{res}}^*.
\end{equation}
When the supremum is attained, an optimal residual is
\[
 R^*=r^*(Y),\qquad
 r^*\in\operatorname*{arg\,max}_{r\in\mathcal R} I(L;r(Y)).
\]
State independence restricts the legitimate law. The objective also
depends on the fault law. Legitimate data alone generally cannot select
an optimizer.

\begin{theorem}[Information beyond feasibility]\label{th:opt}
The optimal value satisfies
\begin{equation}\label{eq:bounds}
 I(L;C)\le I_{\mathrm{res}}^*\le I(L;Y)\le H(L).
\end{equation}
Suppose \(P_{\mathrm f}(F)>0\). The first inequality is strict exactly
when some measurable \(E\subseteq F\) has
\begin{equation}\label{eq:witness}
 P_x(E)=p\quad\text{for all }x\in\mathcal X,\qquad
 P_{\mathrm f}(E\given F)\ne p
\end{equation}
for some \(p\in[0,1]\). If \(P_{\mathrm f}(F)=0\), then \(C=L\)
almost surely. If \(Y\) takes values in a fixed finite set under both
labels, an optimal residual exists.
\end{theorem}

\begin{proof}
The bounds follow because \(C\) is admissible and \(R\) is a function
of \(Y\). For every admissible \(R\), the chain rule gives
\begin{equation}\label{eq:res}
 I(L;R)=I(L;C)+\Prb(C=1)I(L;R\given C=1).
\end{equation}
Indeed, \(R\) determines \(C\), and \(C=0\) determines \(L=0\).
We omit terms on events of probability zero.

Suppose \(P_{\mathrm f}(F)>0\). Both labels occur given \(C=1\).
The last term of \eqref{eq:res} is positive exactly when the two
conditional residual laws differ. If they differ on a set \(B\), take
\(E=F\cap r^{-1}(B)\) and \(p=Q_r(B)\). This gives \eqref{eq:witness}.
Conversely, the residual \((C,\mathbf 1_{\{Y\in E\}})\) is admissible
and gives a strict gain. A supremum exceeds a given value exactly when
some member exceeds that value.

If no fault is feasible, \(C\) distinguishes the labels perfectly.
On a finite observation set every map induces a partition into cells
with equal output. Its information depends only on that partition.
There are finitely many partitions and at least one admissible map.
Hence the supremum is attained.
\end{proof}

Theorems~\ref{th:dimension}--\ref{th:opt} separate three requirements.
Independent gradients establish distinct physical constraints.
Equal probabilities across legitimate states establish admissibility
when feasibility is retained. A change in probability under feasible
faults establishes diagnostic value beyond the exact check.

\section{Decomposition of diagnostic information}\label{sec:split}

We now ask where the evidence for the label resides. The first step
separates the residual from the rest of the measurements without losing
information. The second separates exact violations from variation among
feasible readings.

Choose \(Z=z(Y)\) so a measurable inverse recovers \(Y\) from \((R,Z)\)
almost surely. Then
\begin{equation}\label{eq:invert}
 H(L\given Y)=H(L\given R,Z),\qquad I(L;Y)=I(L;R,Z).
\end{equation}
One can always take \(Z=Y\). A smaller choice often suffices.
For \(Y=(u,v)\) and \(R=v-g(u)\), retain \(Z=u\).
The inverse recovers \(v=R+g(Z)\). More generally, one may replace one
measurement per independent equation if the omitted measurements have
a unique measurable solution given \((R,Z)\). Independent gradients
alone give only a local guarantee. This construction concerns recovery.
The residual must still satisfy \eqref{eq:state} and \eqref{eq:recoverc}.

\begin{theorem}[Four contributions to label entropy]\label{th:split}
Let \(R=r(Y)\) be admissible and let \((R,Z)\) recover \(Y\).
Then
\begin{equation}\label{eq:split}
\begin{aligned}
 H(L)={}&\underbrace{I(L;C)}_{\text{deterministic redundancy}}
 +\underbrace{\Prb(C=1)I(L;R\given C=1)}_{\text{statistical redundancy}}\\
 &+\underbrace{I(L;Z\given R)}_{\text{complementary signal}}
 +\underbrace{H(L\given Y)}_{\text{unresolved uncertainty}}.
\end{aligned}
\end{equation}
All terms are nonnegative. The supremum of the sum of the first two
terms is \(I_{\mathrm{res}}^*\).
The infimum of the third is \(I_{\mathrm{comp}}^*\).
\end{theorem}

\begin{proof}
By \eqref{eq:invert} and the chain rule,
\[
 I(L;Y)=I(L;R)+I(L;Z\given R).
\]
Insert \eqref{eq:res} and add \(H(L\given Y)\). Nonnegativity follows
from the definitions of entropy and mutual information. The first two
terms sum to \(I(L;R)\). The third is \(I(L;Y)-I(L;R)\).
Take the supremum and infimum, respectively.
\end{proof}

\begin{corollary}[One bit under equal priors]
If \(\Prb(L=1)=\Prb(L=0)=1/2\), the four terms in \eqref{eq:split}
sum to one bit. If \(R^*\) exists, their values in order are
\[
 I(L;C),\qquad I_{\mathrm{res}}^*-I(L;C),\qquad
 I_{\mathrm{comp}}^*,\qquad H(L\given Y).
\]
\end{corollary}
\begin{proof}
Use \(h_2(1/2)=1\) and \(I(L;R^*)=I_{\mathrm{res}}^*\).
\end{proof}

The first term measures what we learn from knowing whether the check
passes. The second measures what the residual adds when it passes.
The third measures what the other readings add once the residual is known.
The last term is the uncertainty left after observing all of \(Y\).

This order credits the residual with any information shared with \(Z\).
Its additional value after \(Z\) is \(I(L;R\given Z)\).
If only compressed scores are retained, recovery may fail.
The last term then becomes \(H(L\given R,Z)\) for the retained pair,
provided \(R\) still determines \(C\). The extra uncertainty is
\(I(L;Y\given R,Z)\).

\section{Limits of detection from residuals}

Theorem~\ref{th:split} measures what a chosen residual leaves in the
other readings. Part of that information may be lost by every admissible
residual. A better residual may recover the rest. A classifier can also
make poor use of the information it receives.

Let \(q(R)\in[0,1]\) be the predicted probability that \(L=1\).
Write \(Q_{L\given R}\) for this predicted binary law and
\(P_{L\given R}\) for the true conditional law. Define expected logarithmic
loss in bits by
\[
 \mathcal L(q,R)=\E[-L\log_2 q(R)-(1-L)\log_2(1-q(R))].
\]
A zero probability assigned to the observed label incurs infinite loss.
We set \(0\log_2 0=0\).
For binary laws \(P,Q\), write
\(D_{\mathrm{KL}}(P\Vert Q)=\sum_{\ell=0}^1P(\ell)\log_2(P(\ell)/Q(\ell))\).
Terms with \(P(\ell)=0\) contribute zero.

\begin{theorem}[Three sources of excess loss]\label{th:loss}
For any admissible \(R=r(Y)\) and any predictor \(q\),
\begin{equation}\label{eq:prediction}
\begin{aligned}
 \mathcal L(q,R)
 ={}&\underbrace{H(L\given Y)}_{\text{unresolved uncertainty}}
   +\underbrace{\bigl[I(L;Y)-I_{\mathrm{res}}^*\bigr]}_{\text{unavoidable residual loss}}\\
 &+\underbrace{\bigl[I_{\mathrm{res}}^*-I(L;R)\bigr]}_{\text{residual design loss}}
   +\underbrace{\E D_{\mathrm{KL}}(P_{L\given R}\Vert Q_{L\given R})}_{\text{classifier prediction loss}}.
\end{aligned}
\end{equation}
Each term is nonnegative. The first term is the minimum expected loss
using all measurements. The second satisfies
\begin{equation}\label{eq:loss}
 I_{\mathrm{comp}}^*
 =\inf_{r\in\mathcal R} I(L;Y\given r(Y))
 =\inf_{r\in\mathcal R,\,q}\mathcal L(q,r(Y))-H(L\given Y).
\end{equation}
A residual preserves the full posterior probability exactly when
\(I(L;Y\given R)=0\).

Suppose \(P_{\mathrm f}(F)>0\). Assume that feasible faulty measurements
follow a mixture of legitimate state laws. Thus for some probability
measure \(\nu\) on \(\mathcal X\),
\begin{equation}\label{eq:mix}
 P_{\mathrm f}(B\given F)=\int_{\mathcal X}P_x(B)\,\nu(dx)
 \quad\text{for every measurable }B.
\end{equation}
Then
\[
 I_{\mathrm{res}}^*=I(L;C),\qquad
 I_{\mathrm{comp}}^*=\Prb(C=1)I(L;Y\given C=1).
\]
If all faults are feasible under this assumption, every admissible
residual carries zero label information.
\end{theorem}

\begin{proof}
Condition on \(R\) and expand the logarithm of the probability ratio.
This gives
\[
 \mathcal L(q,R)=H(L\given R)
       +\E D_{\mathrm{KL}}(P_{L\given R}\Vert Q_{L\given R}).
\]
Relative entropy is nonnegative. It vanishes exactly when the laws agree.
Thus \(q(R)=p_R\) attains the minimum \(H(L\given R)\).
The same argument with \(Y\) gives \(H(L\given Y)\).

Since \(R\) is determined by \(Y\), the chain rule gives
\[
 H(L\given R)-H(L\given Y)
 = I(L;Y\given R)= I(L;Y)-I(L;R).
\]
Insert \(I_{\mathrm{res}}^*\) between the last two information values.
This gives \eqref{eq:prediction}. The bounds in \eqref{eq:bounds} and
the definition of the supremum give nonnegativity. Minimizing over \(q\)
and taking the infimum over \(r\) gives \eqref{eq:loss}.
Also,
\[
 I(L;Y\given R)=\E D_{\mathrm{KL}}(P_{L\given Y}\Vert P_{L\given R}).
\]
Indeed, a predictor that sees \(Y\) can output \(p_R\). Its excess loss
over \(p_Y\) is exactly the difference of conditional entropies above.
Hence \(I(L;Y\given R)=0\) exactly when \(p_Y=p_R\) almost surely.

Under \eqref{eq:mix}, every event \(E\) with \(P_x(E)=p\) for all \(x\)
has \(P_{\mathrm f}(E\given F)=p\). Theorem~\ref{th:opt} gives
\(I_{\mathrm{res}}^*=I(L;C)\). Since \(C\) is known from \(Y\) and
\(C=0\) fixes the label, the chain rule gives the stated loss.
If all faults are feasible, \(C=1\) almost surely.
\end{proof}

\subsection{Interpreting the three losses}
The complementary signal in Theorem~\ref{th:split} has two parts.
For any pair \((R,Z)\) that recovers \(Y\) with \(r\in\mathcal R\),
\[
 I(L;Z\given R)
 = \underbrace{I_{\mathrm{comp}}^*}_{\text{unavoidable residual loss}}
 + \underbrace{I_{\mathrm{res}}^*-I(L;R)}_{\text{residual design loss}}.
\]
The first part is common to every admissible design. If it is positive,
no admissible residual preserves all the evidence. If it is zero, one
can approach full preservation. Exact preservation requires attainment.

The design loss measures how far \(R\) falls short of the best admissible
information. The prediction loss measures the cost of using \(q(R)\)
in place of \(p_R\). Improving \(q\) alone can reduce only the last term.
These statements concern expected logarithmic loss. Two predictors can
give the same alarm at a fixed threshold and incur different losses.

\section{Structural redundancy and diagnostic relevance}

Fix the number of independent constraints. Can this count determine
how much a distance residual reveals about a fault? We show that the
same set of constraints permits both zero information and full information
in the small-noise limit.

Consider a clean observation \(W\) under either label. For a legitimate
state \(x\), its clean value lies in \(\M\). The noisy measurement is
\(Y_\sigma=W+\sigma G\). With Gaussian noise the observed feasibility
check can be constant. The clean membership indicator can still be
informative.

We study distance to \(\M\) as a particular statistic. On a curved
set its law can depend on the state at fixed noise levels. We do not
assume that it belongs to \(\mathcal R\). The result below gives a
common limiting law at each fixed clean point. It does not assert
optimality over admissible residuals.

Shapiro, Xie and Zhang~\cite{shapiro} give chi-square limits for
goodness-of-fit tests on manifolds. We need convergence in total
variation. Weak convergence alone does not control the information
in a statistic.

\begin{theorem}[Small-noise limit]\label{th:noise}
Let \(\M\subset\R^m\) be a nonempty closed \(C^2\) embedded submanifold
without boundary. Let \(k=m-\dim\M\ge1\) and
\(\Prb(W\in\M\given L=1)=1\). Define
\[
 C_*=\mathbf 1_{\{W\in\M\}},\qquad
 Y_\sigma=W+\sigma G,\qquad D_\sigma=\dist(Y_\sigma,\M),
\]
where \(G\) is standard Gaussian in \(\R^m\) and independent of \((L,W)\).
For a fixed joint law of \((L,W)\), as \(\sigma\downarrow0\),
\begin{align}
 I(L;D_\sigma)&\longrightarrow I(L;C_*),\label{eq:dist}\\
 I(L;Y_\sigma\given D_\sigma)&\longrightarrow
 \Prb(C_*=1)I(L;W\given C_*=1).\label{eq:lost}
\end{align}
\end{theorem}

\begin{proof}
Fix \(x\in\M\). We first show that
\begin{equation}\label{eq:tv}
 \Law\bigl(\sigma^{-1}\dist(x+\sigma G,\M)\bigr)
 \longrightarrow \Law(\|G_k\|)\quad\text{in total variation},
\end{equation}
where \(G_k\) is standard Gaussian in \(\R^k\). Take local coordinates
\(\phi(u)\) with \(\phi(0)=x\). Choose the columns of \(D\phi(0)\)
to be orthonormal. Let the columns of \(N(u)\) be a local \(C^1\)
orthonormal basis for the normal space. The map
\[
 \Phi(u,v)=\phi(u)+N(u)v
\]
has orthogonal derivative at zero. It has a local inverse of
class \(C^1\). On a small enough neighborhood \(U\) of zero,
\(\dist(\Phi(u,v),\M)=\|v\|\). To see this, take \(y\) near \(x\).
Closedness gives a nearest point on \(\M\). It lies within
\(2\|y-x\|\) of \(x\), hence in the chart for \(y\) close enough to
\(x\). The displacement from that point is normal. Uniqueness of the
local inverse gives the distance formula.

On \(x+\sigma G\in\Phi(U)\), rescale the inverse coordinates by
\(1/\sigma\). Their density, including only the mass of this event, is
\[
 g_\sigma(w)=
 \varphi_m\bigl((\Phi(\sigma w)-x)/\sigma\bigr)
 |\det D\Phi(\sigma w)|,\qquad \sigma w\in U,
\]
and zero elsewhere. Here \(\varphi_m\) is the standard Gaussian density.
Orthogonality gives \(g_\sigma(w)\to\varphi_m(w)\) pointwise.
The integrals tend to one since \(\Phi(U)\) contains a ball about \(x\).
Dominated convergence applied to \(\min(g_\sigma,\varphi_m)\) gives
convergence in \(L^1\). Take the norm of the last \(k\) coordinates.
The discarded mass tends to zero. This proves \eqref{eq:tv}.

On \(C_*=1\), average \eqref{eq:tv} over \(W\) separately for each
possible label. Total variation of a mixture is bounded by the average
of the component distances to the common limit. Dominated convergence
therefore applies. If both labels occur, the two laws of
\(D_\sigma/\sigma\) approach each other in total variation.

Two laws at total variation distance \(\delta\) share a common measure
of mass \(1-\delta\). Take the smaller of their densities relative to
their sum. Reveal whether a draw comes from this common part.
This indicator is independent of the label. Only the remaining mass
can convey information, at most \(\delta\) bits on average.
Rescaling preserves information. Hence
\(I(L;D_\sigma\given C_*=1)\to0\). This also holds if the conditional
label is constant.

Estimate \(C_*\) by
\(\widehat C_\sigma=\mathbf 1_{\{D_\sigma\le\sqrt{\sigma}\}}\).
On \(\M\), \(D_\sigma\le\sigma\|G\|\). Off \(\M\), \(D_\sigma\)
converges almost surely to the positive distance from \(W\) to \(\M\).
Thus the error probability tends to zero. The binary error indicator
and the estimate determine \(C_*\), so
\[
 H(C_*\given D_\sigma)\le h_2(\Prb(\widehat C_\sigma\ne C_*))\to0.
\]
The chain rule yields
\[
 I(L;D_\sigma)-I(L;C_*)=
 I(L;D_\sigma\given C_*)-I(L;C_*\given D_\sigma).
\]
On \(C_*=0\) the label is fixed. Both terms on the right therefore
vanish. This proves \eqref{eq:dist}.

Finally, data processing gives \(I(L;Y_\sigma)\le I(L;W)\).
Take a continuous predictor with values in
\([\epsilon,1-\epsilon]\), where \(0<\epsilon<1/2\). Its expected
logarithmic loss at \(Y_\sigma\) tends to its loss at \(W\) by bounded
convergence. Such predictors can approach the optimal loss at \(W\).
First replace \(p_W\) by \(\epsilon+(1-2\epsilon)p_W\).
This increases expected loss by at most \(-\log_2(1-2\epsilon)\).
Bounded continuous functions are dense in \(L^1(\Law(W))\) by
regularity of Borel probability on \(\R^m\). Approximate the modified
predictor there and clip to the same interval. The loss is Lipschitz
on that interval. Taking the approximation error and then \(\epsilon\)
to zero gives
\(\limsup_{\sigma\downarrow0}H(L\given Y_\sigma)\le H(L\given W)\).
Thus \(I(L;Y_\sigma)\to I(L;W)\). Subtract \eqref{eq:dist} and use
the chain rule with \(C_*\) to obtain \eqref{eq:lost}.
\end{proof}

Write \(a=\Prb(W\notin\M\given L=0)\). Only faulty observations can
leave \(\M\), so \(\Prb(C_*=0)=\pi a\). Equation~\eqref{eq:dist} gives
\[
 \lim_{\sigma\downarrow0}I(L;D_\sigma)
 =H(C_*)-H(C_*\given L)=h_2(\pi a)-\pi h_2(a).
\]
If \(a=0\), the limiting information is zero. The full clean measurement
can still determine the label if the two laws are mutually singular.
If \(a=1\), the distance retains all \(H(L)\) bits in the limit.
Both extremes are possible for the same number of constraints.
The count \(k\) determines the noise law in \eqref{eq:tv}.
The fault probability and the mass outside \(\M\) determine the
limiting information.

\section{Discussion}

\subsection{Selecting constraints}
Start with the fault of interest. A constraint can be independent of the
others and still add no evidence about that fault. Given an existing
residual \(R\), the gain from adding a check \(S\) is \(I(L;S\given R)\).
A positive gain means that the check distinguishes cases that \(R\)
alone leaves uncertain.

State independence must hold for the pair \((R,S)\) if it is to serve
as an admissible residual. Checking the two marginal distributions
separately is insufficient. Their dependence may change with the state.
This distinction matters when combining several physical checks.

\subsection{Physics-informed learning}
The role of a physical constraint depends on what reaches the classifier.
If the classifier sees only \(R\), Theorem~\ref{th:loss} gives its best
possible expected loss. If it also sees \(Z\), the minimum loss decreases
by \(I(L;Z\given R)\). The gain can be positive even when the residual
is optimal among admissible residuals.

When \(R\) is computed from \(Y\), adding it to the full observation
gives \(I(L;Y,R)=I(L;Y)\). A physical feature may still help a
classifier learn from limited data. The feature can make a useful
relationship easier to estimate. The identities here do not predict
the size of that learning benefit.

\subsection{Data-driven detection}
A detector trained on the full measurements can exploit a change in the
frequency of legitimate states. Under \eqref{eq:mix}, that change is
invisible to an admissible residual among feasible observations.
A detector that uses this evidence may also respond to a legitimate
change in the state distribution. Its false alarm rate can then vary
across states.

The information values refer to a specified population. Changing the
fault law or the label prior can change the best residual. Normal data
can support checks of state independence. Quantifying diagnostic value
also requires a fault model or evidence about faulty measurements.
The four terms describe information in observations. They do not identify
which physical mechanism caused a fault.

\section{Conclusion}

The measurements determine how much diagnostic information is available.
The admissibility conditions limit how much a residual can preserve.
The predicted probabilities determine how well the classifier uses
what remains. Theorem~\ref{th:split} locates the evidence in the
measurements. Theorem~\ref{th:loss} identifies which part of the loss
can be reduced by changing the residual or the classifier.


\begin{thebibliography}{11}
\bibitem{chow}
E.~Y. Chow and A.~S. Willsky (1984).
\href{https://doi.org/10.1109/TAC.1984.1103593}{Analytical redundancy and the design of robust failure detection systems}.
\emph{IEEE Trans. Automat. Control} \textbf{29}, 603--614.

\bibitem{star}
M. Staroswiecki and G. Comtet-Varga (2001).
\href{https://doi.org/10.1016/S0005-1098(01)00005-X}{Analytical redundancy relations for fault detection and isolation in algebraic dynamic systems}.
\emph{Automatica} \textbf{37}, 687--699.

\bibitem{wu}
Y. Wu and S. Verd\'u (2010).
\href{https://doi.org/10.1109/TIT.2010.2050803}{R\'enyi information dimension: Fundamental limits of almost lossless analog compression}.
\emph{IEEE Trans. Inform. Theory} \textbf{56}, 3721--3748.

\bibitem{diagnosis}
D. Eriksson, E. Frisk and M. Krysander (2013).
\href{https://doi.org/10.1016/j.automatica.2013.02.045}{A method for quantitative fault diagnosability analysis of stochastic linear descriptor models}.
\emph{Automatica} \textbf{49}, 1591--1600.

\bibitem{ancillary}
M. Ghosh, N. Reid and D.~A.~S. Fraser (2010).
\href{https://utstat.toronto.edu/reid/research/A20n41.pdf}{Ancillary statistics: A review}.
\emph{Statist. Sinica} \textbf{20}, 1309--1332.

\bibitem{pivot}
G. Louppe, M. Kagan and K. Cranmer (2017).
\href{https://proceedings.neurips.cc/paper_files/paper/2017/hash/48ab2f9b45957ab574cf005eb8a76760-Abstract.html}{Learning to pivot with adversarial networks}.
\emph{Advances in Neural Information Processing Systems} \textbf{30}.

\bibitem{invariant}
H. Zhao, C. Dan, B. Aragam, T.~S. Jaakkola, G.~J. Gordon and P. Ravikumar (2022).
\href{https://jmlr.org/papers/v23/21-1078.html}{Fundamental limits and tradeoffs in invariant representation learning}.
\emph{J. Mach. Learn. Res.} \textbf{23}(340), 1--49.

\bibitem{geiger}
B.~C. Geiger and G. Kubin (2016).
\href{https://doi.org/10.3390/e18110410}{Information-theoretic analysis of memoryless deterministic systems}.
\emph{Entropy} \textbf{18}, 410.

\bibitem{lu}
N. L\"u and X. Yu (2009).
\href{https://hgxb.cip.com.cn/CN/Y2009/V60/I9/2252}{Fault diagnosis in TE process based on feature selection via second order mutual information}.
\emph{CIESC Journal} \textbf{60}, 2252--2258.

\bibitem{score}
T. Gneiting and A.~E. Raftery (2007).
\href{https://doi.org/10.1198/016214506000001437}{Strictly proper scoring rules, prediction, and estimation}.
\emph{J. Amer. Statist. Assoc.} \textbf{102}, 359--378.

\bibitem{shapiro}
A. Shapiro, Y. Xie and R. Zhang (2019).
\href{https://arxiv.org/abs/1909.05229}{Goodness-of-fit tests on manifolds}.
arXiv:1909.05229.

\end{thebibliography}
\end{document}